%% file: main.tex
\documentclass[conference]{IEEEtran}
\usepackage{times}

\usepackage[numbers,sort&compress]{natbib}
\usepackage{multicol}
\usepackage[bookmarks=true,hidelinks]{hyperref}
\usepackage{xcolor}
\usepackage{xspace}
\usepackage{graphicx}
\usepackage{capt-of}
\usepackage{lipsum}
\usepackage{amsmath,amssymb}
\usepackage{booktabs}

\newcommand{\bench}{DexRetargetBench\xspace}
\newcommand{\method}{LeanRetarget\xspace}

\makeatletter
\let\@oldmaketitle\@maketitle
\renewcommand{\@maketitle}{\@oldmaketitle
  \vspace{0.2\baselineskip}
  {\centering
    \setlength{\abovecaptionskip}{3pt}
    \includegraphics[width=\textwidth]{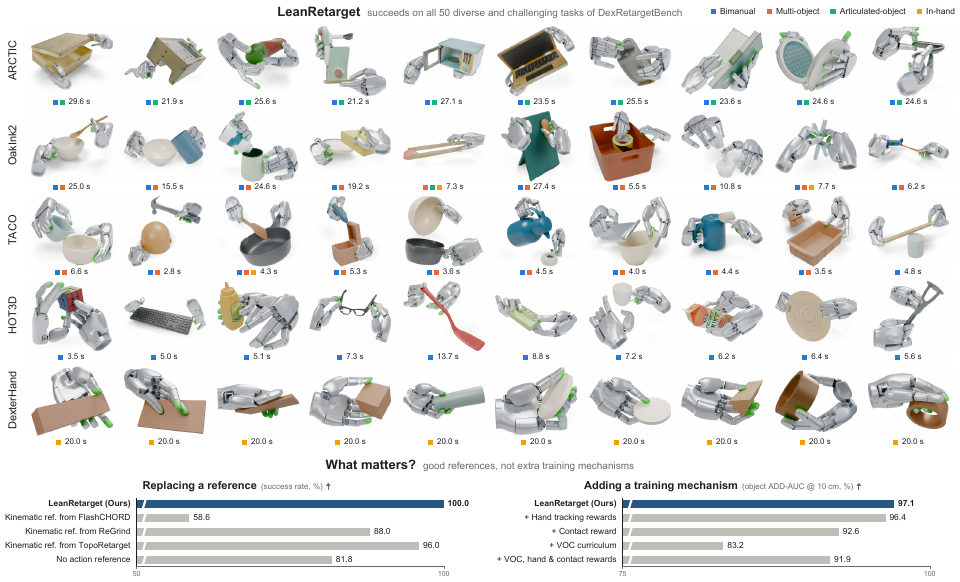}
    \captionof{figure}{\textbf{Streamlined retargeting across 50 diverse dexterous interactions.} To examine whether we are overcomplicating physics-based retargeting, we develop \method, which gives RL better starting points instead of elaborate training mechanisms. Top: it succeeds on all 50 diverse and challenging tasks of \bench~\cite{yu2026dexretargetbench}. Bottom: replacing either of its references lowers the success rate (left), whereas adding training mechanisms used by existing methods does not improve tracking accuracy (right). Bars start at 50\% (left) and 75\% (right).}
    \label{fig:teaser}\par}
  \vspace{-6pt}
  }
\makeatother

\definecolor{berkeleyblue}{HTML}{002676}
\hypersetup{pdftitle={LeanRetarget: Are We Overcomplicating Physics-Based Dexterous Retargeting?},
  colorlinks=true, linkcolor=black, citecolor=black, urlcolor=berkeleyblue}

\begin{document}

\title{LeanRetarget: Are We Overcomplicating Physics-Based Dexterous Retargeting?}

\newcommand{\aff}[1]{\textsuperscript{#1}}
\makeatletter\def\@IEEEauthorblockAtopspace{0.75ex}\makeatother
\author{\IEEEauthorblockN{Mingrui Yu\aff{1,*},
Yufei Jia\aff{2,*},
Hao-Fang Cheng\aff{1},
Changhao Wang\aff{3},
Yongpeng Jiang\aff{2},\\
Shuqi Zhao\aff{1},
Yixiao Wang\aff{1},
Masayoshi Tomizuka\aff{1,$\dagger$}}
\IEEEauthorblockA{\aff{1}UC Berkeley\quad
\aff{2}Tsinghua University\quad
\aff{3}Stanford University\\
\aff{*}Equal contribution\quad
\aff{$\dagger$}Corresponding author\\[0.75ex]
Project page: \url{https://lean-retarget.github.io/}}}

\maketitle
\setcounter{figure}{1}

\input{sections/abstract}

\IEEEpeerreviewmaketitle

\input{sections/introduction}
\input{sections/related_work}

\input{sections/leanretarget}
\input{sections/experiments}
\input{sections/conclusion}

\bibliographystyle{plainnat}
\bibliography{references}

\input{sections/appendix}

\end{document}

%% file: sections/abstract.tex
\begin{abstract}
Physics-based retargeting turns human demonstrations into physically feasible robot interactions, enabling scalable data generation for dexterous manipulation. To address the high-dimensional, nonconvex optimization problem of contact-rich hand-object interactions, existing methods have introduced increasingly complex training mechanisms, such as dynamics curricula and various forms of contact supervision, that reshape or augment the problem. But are these mechanisms truly necessary, or even beneficial? To examine this question, this abstract revisits what makes retargeting difficult to solve. We identify two aspects that can largely be addressed before reinforcement learning (RL): preserving hand-object spatial relationships across embodiments and determining the actions needed to track the resulting motion under robot dynamics. Addressing both provides favorable starting points for RL in state and action spaces, respectively, yet existing methods tend to focus on the former. Guided by this insight, we develop from the ground up a streamlined retargeting framework, \method, that builds on well-designed kinematic and actuator-aware action references, leaving RL to focus on contact interactions and feedback corrections without elaborate training mechanisms. We evaluate it on 50 diverse and challenging hand-object interaction sequences from the \bench benchmark. Despite its simplicity, \method achieves a 100\% success rate, substantially outperforms existing methods in tracking accuracy and action quality, and is 10$\times$ faster than the RL baselines. Our findings suggest that improving the starting point for learning can make the underlying problem substantially easier to solve, offering a simpler and more effective alternative to adding complexity to the learning process itself.\parfillskip=0pt\par

\end{abstract}

%% file: sections/introduction.tex
\section{Introduction}
\label{sec:introduction}

Large-scale, high-quality robot data are the foundation of learning dexterous manipulation. However, due to the morphological differences between human and robot hands and the lack of tactile feedback, many complex dexterous tasks are difficult to teleoperate. Physics-based retargeting leverages physics simulation to convert human demonstrations into physically feasible robot interactions, offering a promising path toward scalable synthesis of such data~\cite{li2025maniptrans, zhao2026dexmachina, pan2026spider, zhu2026chord, lee2026flashdexretarget, feng2026regrind, luo2026dexmimic, yang2026dextag, liang2026contrack}. A similar paradigm has become relatively mature for humanoid locomotion and whole-body control~\cite{luo2026sonic, liao2026beyondmimic, liao2026supermimic}.

Unlike humanoid motion tracking, which primarily controls the robot's own motion, dexterous manipulation requires controlling external objects indirectly through hand-object contacts, where the high-dimensional action space, complex contact dynamics, and frequent contact mode switches make physics-based retargeting a difficult optimization problem. To tackle this challenge, existing methods introduce increasingly elaborate mechanisms, such as dynamics curricula that modify the underlying dynamics (e.g., virtual object controllers and gravity curricula)~\cite{zhao2026dexmachina, zhu2026chord, lee2026flashdexretarget, feng2026regrind} and various forms of contact supervision that augment the learning objective~\cite{li2025maniptrans, zhao2026dexmachina, zhu2026chord, liang2026contrack, yang2026dextag}. Despite this growing algorithmic complexity, substantial room for improvement remains in tracking accuracy, action quality, and computational efficiency. \textit{But is this problem really as difficult to solve as the complexity of existing methods suggests? Are these elaborate mechanisms truly necessary, or are we overcomplicating physics-based dexterous retargeting?}

To investigate these questions, we build on \bench\footnote{\url{https://dexretargetbench.github.io/}}~\cite{yu2026dexretargetbench}, a recently released unified benchmark of diverse and challenging tasks, and reconsider what makes physics-based retargeting difficult in the first place. At its core, the problem involves preserving hand-object spatial relationships across embodiments, accounting for robot dynamics and actuation, and realizing desired object motions through physical contact. The first two can largely be addressed before reinforcement learning (RL) training, yet existing methods tend to focus on the former. Well-designed kinematic and actuator-aware action references provide complementary starting points for RL, facilitating long-horizon exploration and credit assignment in state space and local exploration in action space, respectively. This motivates us to improve the starting points for learning rather than reshape the optimization problem itself. Building on this insight, we develop \textbf{\method}\footnote{By ``lean'', we mean efficient and free of unnecessary complexity.}, a streamlined framework that leaves RL to focus on contact interactions and feedback corrections without elaborate training mechanisms.

On \bench, \method achieves a 100\% success rate across all 50 sequences while delivering substantially higher tracking accuracy and action quality at one-tenth the computational time of the RL baselines. Through systematic experiments and controlled ablations, we examine the roles of reference design and individual training mechanisms. Our findings suggest that well-designed references can make even challenging retargeting problems substantially easier to solve, reducing the need for elaborate training mechanisms. We are indeed overcomplicating the problem: even for highly dexterous interactions, it is not as difficult to solve as the complexity of existing methods suggests. More broadly, the inherent complexity of dexterous interactions does not necessarily demand an equally complex learning process. Our main contributions are twofold:
\begin{enumerate}
    \item \textbf{Rethinking the Sources of Difficulty}: We revisit what makes physics-based retargeting difficult and identify two aspects that can largely be addressed before RL: spatial alignment across embodiments and actuation compensation. The resulting kinematic and actuator-aware action references give RL favorable starting points in state and action spaces, and controlled ablations show that they matter far more than any training mechanism.
    \item \textbf{Achieving More with Less}: Building on the two references, we develop \method, a streamlined retargeting framework that achieves superior tracking accuracy, action quality, and computational efficiency without dynamics curricula or contact supervision. Simple and reliable, it offers a clean yet strong baseline for future research, and a tool that agentic methods can call to turn human demonstrations into robot data.
\end{enumerate}

%% file: sections/related_work.tex
\section{Related Work}
\label{sec:related_work}

A broad line of work learns dexterous manipulation by tracking desired object trajectories or configurations~\cite{dasari2023pgdm, chen2024objdex, liu2025dextrack, lum2025human2sim2robot, kedia2026simtoolreal}. Physics-based retargeting applies this formulation to human demonstrations, which also show how the hands move and interact with the objects. Most physics-based retargeting methods follow a two-stage paradigm: they first construct a kinematic reference for the robot hand and then refine it under physical constraints.

\textbf{Retargeting paradigms.} Formulated as an optimization problem, physics-based retargeting can be solved either by trajectory optimization or by RL. Model predictive control (MPC) directly optimizes action sequences under simulated dynamics~\cite{pan2026spider}; it requires no training, but its planned action sequences are not robust when replayed in open loop, online replanning is far slower than real time, and it hinders effective domain randomization. RL-based approaches learn feedback policies to track reference trajectories, training either a separate policy for each trajectory~\cite{li2025maniptrans, zhao2026dexmachina, zhu2026chord, liang2026contrack, feng2026regrind} or a shared policy across multiple trajectories~\cite{lee2026flashdexretarget, luo2026dexmimic, yang2026dextag}. Shared policies benefit from experience sharing and amortized training costs, whereas trajectory-specific policies can specialize to more challenging sequences that demand greater dexterity.

\textbf{Kinematic reference construction.} Kinematic retargeting provides the references tracked by MPC or RL. Most approaches optimize robot hand configurations to match human wrist poses and hand keypoints under kinematic constraints~\cite{pan2026spider, zhao2026dexmachina, zhu2026chord}. Recent interaction-preserving approaches minimize the Laplacian deformation of hand-object interaction meshes to preserve local hand-object spatial relationships, reporting higher-quality references~\cite{feng2026regrind, wu2026toporetarget}.

\textbf{RL training mechanisms.} To address the challenges of contact-rich trajectory optimization, existing methods adopt a variety of training strategies that differ across methods. Curriculum learning progressively increases task difficulty, including virtual object controllers that gradually reduce external assistance~\cite{zhao2026dexmachina, zhu2026chord, lee2026flashdexretarget} and gravity curricula~\cite{feng2026regrind}. Contact guidance is also widely adopted, ranging from fingertip contact-force rewards~\cite{li2025maniptrans} and contact event or position matching~\cite{zhao2026dexmachina, liang2026contrack, yang2026dextag} to object-centric contact-wrench guidance~\cite{zhu2026chord}. Beyond uniform reference state initialization~\cite{li2025maniptrans, zhu2026chord, feng2026regrind}, adaptive reset strategies improve learning efficiency by allocating training effort to challenging trajectory segments, including adaptive mid-trajectory resets~\cite{liang2026contrack} and value-guided reset allocation~\cite{luo2026dexmimic}.

%% file: sections/leanretarget.tex
\section{\method}
\label{sec:leanretarget}

\begin{figure*}[t]
    \centering
    \includegraphics[width=\textwidth]{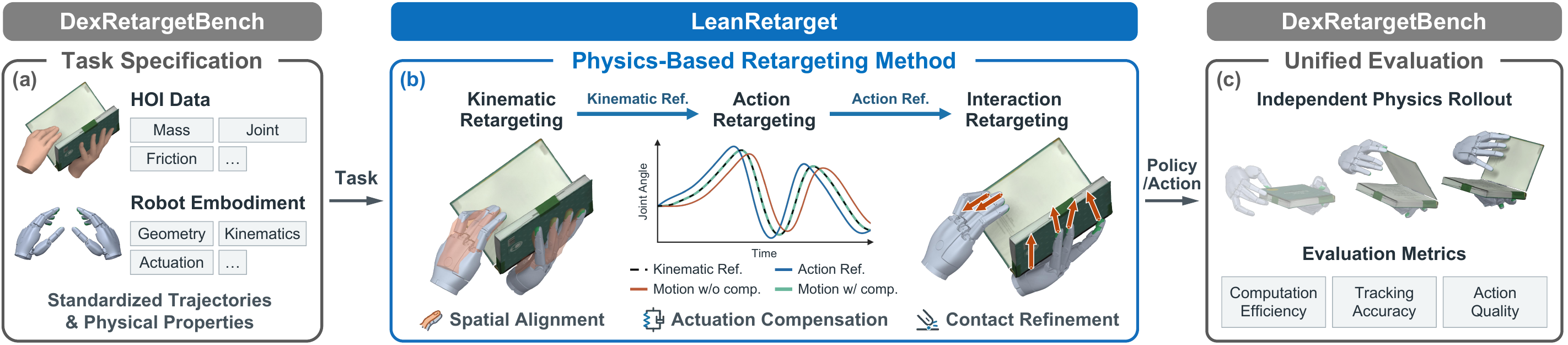}%
    \caption{\textbf{Overview of \method.} (a)~A retargeting task is specified by \bench~\cite{yu2026dexretargetbench}. (b)~\method progressively addresses spatial alignment, actuation compensation, and contact refinement through kinematic retargeting, action retargeting, and RL-based interaction retargeting, respectively. Kinematic retargeting constructs a kinematic reference that preserves the hand-object spatial relationships of the demonstration. Action retargeting converts it into an action reference that accounts for the actuator dynamics, so that the resulting robot motion tracks the kinematic reference instead of lagging behind it. Starting from both references, RL is left with the contact forces that move the objects and with feedback corrections. (c)~\bench evaluates the resulting policy in independent physics rollouts.}
    \label{fig:method}
\end{figure*}

A retargeting task (Fig.~\ref{fig:method}(a)) is defined by a human demonstration $\mathcal{D} = \{(\mathbf{h}_t, \mathbf{o}_t)\}_{t=1}^{T}$, where $\mathbf{h}_t$ is the human hand pose and $\mathbf{o}_t$ is the object state at frame $t$. Given $\mathcal{D}$, a method must produce robot actions that move the objects along the reference trajectory $\mathbf{o}_{1:T}$. We revisit what makes physics-based retargeting difficult and build \method on the answer. As shown in Fig.~\ref{fig:method}(b), each of its three phases addresses one aspect of this difficulty. Appendices~\ref{app:kinematic_retarget}--\ref{app:interaction_retarget} give the details.

\subsection{Rethinking the Difficulty of Physics-Based Retargeting}
\label{sec:motivation}

\textbf{Objective.} The primary objective of retargeting is defined on the objects: the robot must move them along the reference trajectory $\mathbf{o}_{1:T}$ through its own contacts. Staying close to the human hand motion and contact pattern is desirable but secondary: given the differences in hand morphology, it cannot be exact and should not come at the expense of object tracking.

\textbf{Sources of difficulty.} Finding actions that realize the object motion is a highly nonconvex search over a high-dimensional action space, and contact can make it non-differentiable as well. It involves three aspects. (1)~\emph{Spatial alignment.} The hand-object spatial relationships of the demonstration must be preserved on a robot hand of different morphology. (2)~\emph{Actuation compensation.} The actions needed to track the resulting motion must account for robot dynamics and actuation, as commanding the desired positions does not reach them. (3)~\emph{Contact interaction.} Actions affect the objects only through contact, and the dynamics change drastically across contact modes. The first two aspects concern the robot's motion rather than the contact forces that move the objects, so they can largely be addressed by efficient trajectory optimization before RL.

\textbf{The role of references.} Addressing the first two aspects yields a kinematic reference and an action reference, which give RL a good starting point in state space and action space, respectively. (1)~\emph{State space.} Episodes are reset to states of the kinematic reference. If these states are nearly feasible, RL first learns to complete the task from those near the end of the trajectory, where little remains to be done, and the critic then propagates the learned values back to earlier states. This matters most before contact, where actions have little immediate effect on the object tracking reward but determine later contact and task success. (2)~\emph{Action space.} The action reference provides the nominal action, a good initialization for policy optimization that eases the nonconvex search over the high-dimensional action space. The two are complementary: the kinematic reference helps long-horizon exploration and credit assignment, and the action reference helps local exploration. Both leave the dynamics and the objective of RL training unchanged and only change where its search starts. The training mechanisms examined next instead change the RL problem itself: dynamics curricula modify its dynamics, and contact supervision augments its objective.

\textbf{Dynamics curricula.} Virtual object controllers (VOCs)~\cite{zhao2026dexmachina,zhu2026chord,lee2026flashdexretarget} and gravity curricula~\cite{feng2026regrind} first train under simplified dynamics and then gradually remove the simplification. This helps only if the solution to the easier problem is a good starting point for the harder one, which may not hold under frequent contact mode switches. (1)~\emph{Solutions that do not transfer.} A strong VOC moves the object along its reference whether or not the robot makes effective contacts, so the policy can come to rely on it. Because contact changes the dynamics abruptly, such a behavior can be far from any unassisted solution, and thus a poor starting point. (2)~\emph{A weaker learning signal.} Under a strong VOC, the object tracking error stays small even for poor actions, so the reward says little about which actions are good. As a result, methods using a VOC rely on strong auxiliary rewards for contact and motion imitation~\cite{zhao2026dexmachina,zhu2026chord,lee2026flashdexretarget}. (3)~\emph{Slower training.} Each time the dynamics change, the learned values become outdated: values learned with assistance overestimate the returns without it. For off-policy RL algorithms, the replay buffer also mixes data collected under different dynamics. In both cases, samples are spent correcting the values rather than improving the policy. \method therefore trains directly under the unmodified dynamics, which is both effective and more efficient.

\textbf{Contact supervision.} Contact measured during the demonstration, for example by a tactile glove, is an observation in its own right. When demonstrations provide only 3D geometric trajectories, many methods instead infer contact labels from hand-object distances for contact guidance~\cite{li2025maniptrans,zhao2026dexmachina,zhu2026chord,liang2026contrack,yang2026dextag}, but we see reasons not to impose them as targets. (1)~\emph{No independent information.} The labels are computed from the geometry and carry no information beyond it. (2)~\emph{Unreliable targets.} Thresholding reduces continuous distances to binary labels, so a millimeter-scale pose error can flip a label, and even a correct human contact pattern need not suit a robot hand of different morphology. (3)~\emph{A means, not an objective.} Contact is how the robot moves the object, not what it is asked to achieve. Under the unmodified dynamics, the object tracking reward can only be earned through contacts that actually move the object, so the robot can discover the contacts that suit its own hand through contact-implicit exploration. Note that we do not claim that contact information is useless; we ask whether it can be preserved in continuous form in the kinematic reference, avoiding the need for explicit targets.

\subsection{Phase 1: Kinematic Retargeting}
\label{sec:kinematic_reference}

Phase 1 addresses spatial alignment across embodiments, constructing a kinematic reference that preserves the hand-object spatial relationships of the demonstration. Recent methods~\cite{feng2026regrind,wu2026toporetarget} highlight the importance of high-quality kinematic references. They use interaction meshes~\cite{yang2025omniretarget} built from hand keypoints and sampled object points through per-frame Delaunay triangulation. By examining this formulation, we find that it essentially captures \emph{two basic geometric constraints}: (1) aligning hand keypoints in the object frame and (2) preserving their relative positions within the hand. Expanding the objective shows that the object-point coordinates cancel out, and both the point sampling and the abrupt changes in mesh connectivity between frames affect only the weights of these two constraints. This suggests a simpler approach: directly tracking object-frame keypoint positions and relative positions between neighboring keypoints on a fixed hand skeleton. We provide the mathematical derivation in Appendix~\ref{app:interaction_mesh}.

Human and robot hands differ in shape and finger length, making it impossible to accurately match all hand keypoints, so we prioritize the most important ones. Contact-distance weighting~\cite{wu2026toporetarget} is one effective option, but its rule needs careful tuning. We find that a simpler rule suffices: always prioritizing the fingertips, which matter not only for contact, but also for preserving how fingers move around objects. Under collision avoidance, small fingertip errors can lead to very different hand-object configurations, i.e., different local minima, that may be difficult for later RL to correct, while palm or finger-base errors are easier to adjust. We therefore adopt a fixed-weight objective: tracking object-frame fingertip positions and their vectors from the last finger joints (approximating fingertip orientation), with a smaller weight on the wrist pose. Collision constraints prevent hand-object penetration. After solving the frames sequentially, we optimize the full trajectory jointly for smoothness. This simple method already yields high-quality kinematic references that retain the contact information of the demonstration in continuous form.

\subsection{Phase 2: Action Retargeting}
\label{sec:action_reference}

A kinematic reference specifies where the robot should be, but not what actions are needed to reach it. Robot arms have substantial inertia, and impedance or admittance control is often used for compliant motion and stable contact. These factors can limit the control bandwidth, causing the robot to lag behind the reference. Accurate tracking therefore requires feedforward commands that account for the actuator dynamics. Directly using the kinematic reference as the action leaves this compensation to RL, increasing its exploration complexity. This is evident in existing methods: the imitation stage of ManipTrans~\cite{li2025maniptrans} and the early stage of VOC curricula~\cite{zhao2026dexmachina,zhu2026chord,lee2026flashdexretarget} mainly train the policy to follow the hand reference, spending RL samples on what can be solved efficiently before RL.

Phase 2 performs this actuation compensation with gradient-based optimization before RL training. Given the kinematic reference $\mathbf{q}^{\mathrm{ref}}_{1:T}$, we compute an actuator-aware action reference $\mathbf{a}^{\mathrm{ref}}_{1:T-1}$ that enables accurate tracking under the nominal robot dynamics. Starting from inverse-dynamics feedforward commands, iLQR~\cite{li2004ilqr,tassa2014control} refines the whole command sequence so that its simulated rollout tracks the kinematic reference. Across our 50 evaluation sequences, commanding the kinematic reference itself leaves the fingertips 31.0\,mm away from it on average, whereas the action reference reduces this error to 0.5\,mm (Appendix~\ref{app:action_tracking}). This step focuses on the robot's own motion and leaves interactions to RL refinement. Separating the two gives RL a better starting point in action space and reduces the need for exploration.

\subsection{Phase 3: Interaction Retargeting}
\label{sec:rl}

With both references in place, RL is left with what they lack: the contact forces that move the objects, and feedback that corrects deviations. We use RL rather than MPC because it produces a feedback controller rather than an action sequence and readily incorporates domain randomization for robustness.

We train one policy per task with FlashSAC~\cite{kim2026flashsac}. \textit{Residual policy.} The policy outputs a residual on the action reference, $\mathbf{a}_t = \mathbf{a}^{\mathrm{ref}}_t + \Delta\mathbf{a}_t$ with $\Delta\mathbf{a}_t \sim \pi(\,\cdot \mid \mathbf{s}_t)$. The observation $\mathbf{s}_t$ contains standard tracking inputs, including the histories of robot and object states and robot actions, and the reference robot and object states. \textit{Object-centric reward.} The main reward terms are exponential kernels on the object tracking errors, and a penalty on command acceleration favors smooth actions. Robot tracking and contact rewards are optional. \textit{Episodes.} Each episode starts from a state of the kinematic reference. 10\% of episodes start at the first frame and run the whole trajectory. The others start at frames drawn by return-based sampling~\cite{liao2026supermimic}, which favors segments with currently low returns, and are truncated after a fixed horizon with bootstrapping. An episode terminates with a penalty when an object deviates from its reference beyond given thresholds. Following Section~\ref{sec:motivation}, there is no dynamics curriculum.

%% file: sections/experiments.tex
\section{Preliminary Results}
\label{sec:experiments}

\subsection{Experimental Setup}
\label{sec:setup}

\textbf{Tasks.} We evaluate on Set~1 of the \bench benchmark~\cite{yu2026dexretargetbench}, which consists of 50 curated interaction sequences from five public hand-object interaction (HOI) datasets, ARCTIC~\cite{fan2023arctic}, OakInk2~\cite{zhan2024oakink2}, HOT3D~\cite{banerjee2025hot3d}, TACO~\cite{liu2024taco}, and DexterHand~\cite{liang2026dextercap}, covering bimanual, multi-object, articulated-object, and in-hand manipulation, rather than simple grasping. All sequences are converted into a common representation and keep the original demonstration speed. Fig.~\ref{fig:teaser} (top) shows their attributes and durations. Physical properties missing from the datasets, such as object mass and joint friction, are assigned realistic values.

\textbf{Environment.} All methods share the physics engine, object models, and robot model but choose their own control frequency. Retargeting and evaluation are in MuJoCo/MJWarp~\cite{todorov2012mujoco,mujocowarp2025}. All tasks use Sharpa Wave hands. Human demonstrations and policy control are both at 30\,Hz.

\textbf{Evaluation.} \bench independently rolls out each method's policies or action sequences (Fig.~\ref{fig:method}(c)). We report metrics along its three task-agnostic axes. \emph{Tracking accuracy} measures how closely the objects follow their reference trajectories. \emph{Action quality} measures the smoothness of the robot's motion and the quality of its contacts. \emph{Computational efficiency} measures the time required to produce robot actions from a demonstration and is essential for scalable data synthesis. Whether a method trains one policy per trajectory or a single shared policy, each trajectory is evaluated separately. Each sequence is rolled out with 10 evaluation seeds. As the nominal physics is deterministic, the seeds differ in a weak random force and torque applied to every free object, which separates the seeds rather than testing robustness.

\textbf{Metrics.} We follow the metric definitions of \bench, scored at 30\,Hz. \emph{Success rate (SR)} is its SR-Obj-Max, which judges only the objects: a rollout succeeds if, at every frame, each object's mean surface-point distance to the reference stays within 5\,cm, each part's orientation error within $30^\circ$, and each hinge's angle error within $30^\circ$. The distance is measured on 128 points sampled on the surface of each part, an articulated object counts as one object, and an incomplete or invalid rollout fails. \emph{AUC$_\mathrm{all}$} is its AUC10-All, the area under the accuracy curve up to 10\,cm: the mean over frames of $\max(1 - d_t/10\,\mathrm{cm},\,0)$, where $d_t$ is the mean distance of the surface points of all scored parts to the reference at frame $t$. It is 100\% for perfect tracking, counts invalid or missing frames as 0, and is averaged over all rollouts, successful or not. Both are averaged over the sequences with equal weight and then over the evaluation seeds. \emph{RL time} is the training time per second of demonstration to the first checkpoint with 100\% SR, or the full budget if none, reflecting how fast a solution is found.

\input{sections/table_ablation}

\subsection{Roles of References and Training Mechanisms}
\label{sec:ablation}

Table~\ref{tab:ablation} tests the analysis in Section~\ref{sec:motivation} by changing one component of \method at a time and keeping the rest of the pipeline unchanged. The first two groups replace one of the two references with a weaker alternative, to measure how much each starting point contributes. The third group adds training mechanisms that \method leaves out, to see whether they still help once both references are in place.

\textbf{Kinematic reference.} The kinematic reference gives RL its starting point in state space: episodes are reset to its states, so these should be nearly feasible and preserve the hand-object spatial relationships of the demonstration. We replace our Phase~1 with the kinematic retargeting of three existing methods. The reference of FlashCHORD, the open-source implementation released with CHORD~\cite{zhu2026chord}, is the worst, with SR falling from 100.0\% to 58.6\% and AUC from 97.1\% to 68.4\%, as it has no collision constraints: its states may penetrate the objects and are far from feasible. ReGrind~\cite{feng2026regrind} and TopoRetarget~\cite{wu2026toporetarget} both build interaction meshes and enforce collision constraints, and both do far better. TopoRetarget outperforms ReGrind (96.0\% against 88.0\% SR) owing to its weighting by contact distance, which emphasizes the hand points close to the objects. Ours performs as well or better: it has the highest SR and AUC, with an RL time on par with TopoRetarget, without rebuilding interaction meshes at each frame or sampling object surface points. Always prioritizing the fingertips on a fixed hand skeleton (Section~\ref{sec:kinematic_reference}) is thus sufficient.

\textbf{Action reference.} The action reference gives RL its starting point in action space. To remove it, we add the policy's residual to the kinematic reference instead, $\mathbf{a}_t = \mathbf{q}^{\mathrm{ref}}_t + \Delta\mathbf{a}_t$, so that the nominal action is the desired position itself. SR drops by 18.2 points and AUC by 7.5 points, and finding a solution takes 1.6$\times$ the RL time. Commanding the desired positions does not reach them, so without actuation compensation the nominal action already lags behind the kinematic reference. RL then has to learn the compensation by exploration, on top of the contact interactions: it loses its good starting point in action space.

\textbf{Hand tracking rewards.} By default, \method rewards only object tracking, with a penalty on command acceleration. Adding rewards for following the reference hand motion makes RL reach 100\% SR slightly sooner (22.4$\times$ against 26.5$\times$) but lowers AUC from 97.1\% to 96.4\%. In other words, even without them, RL learns well: slightly slower to reach 100\% SR, but with a higher AUC. This agrees with the objective in Section~\ref{sec:motivation}: staying close to the human hand motion is secondary and should not come at the expense of object tracking.

\textbf{Contact reward.} Adding FlashCHORD's contact reward keeps SR at 100\% but lowers AUC by 4.5 points and slightly lengthens training. Contact targets inferred from the demonstration geometry carry no information beyond what the kinematic reference already holds, and a human contact pattern need not suit the robot hand. Imposing them therefore limits the exploration of better solutions, while the object tracking reward alone already lets the robot discover the contacts that suit its own hand.

\textbf{VOC curriculum.} Training with FlashCHORD's VOC curriculum lowers SR by 23.0 points and AUC by 13.9 points, at 2.6$\times$ the RL time, as its solutions may not transfer: a policy trained under strong assistance can come to rely on it, and what it learns can be far from any unassisted solution. Adding hand and contact rewards on top of the VOC cuts the SR drop to 4.4 points, showing its reliance on auxiliary rewards: under a VOC, the object tracking reward says little about which actions are good, so the learning signal must come from elsewhere. This combination is the recipe of existing VOC-based methods~\cite{zhao2026dexmachina,zhu2026chord,lee2026flashdexretarget}, yet it still falls short of \method in both SR and AUC and needs 2.1$\times$ the RL time, consistent with the samples spent on correcting the values each time the dynamics change.

\textbf{Summary.} The two references matter far more than any training mechanism. Weakening either reference costs between 4 and 41 points of SR, whereas none of the added mechanisms improves SR or AUC, and a VOC makes both clearly worse. Each result matches its analysis in Section~\ref{sec:motivation}.

\subsection{Comparison with Existing Methods}
\label{sec:comparison}

\bench maintains a public leaderboard\footnote{\url{https://dexretargetbench.github.io/\#leaderboard}} on which \method is compared with existing methods under the setup above. As the leaderboard is continuously updated with new and re-evaluated methods, we refer readers to it for the up-to-date quantitative comparison.

To put this comparison in context, we briefly introduce three representative baselines, which cover the training mechanisms examined in Section~\ref{sec:motivation} as well as MPC. \emph{FlashCHORD}~\cite{zhu2026chord} trains one RL policy per trajectory with a VOC curriculum and a contact-wrench reward. \emph{FlashDexRetarget}~\cite{lee2026flashdexretarget} trains a single RL policy across many trajectories; its released code uses a VOC curriculum, hand tracking rewards, and a hand-object interaction reward on continuous fingertip-object distances rather than binary contact labels. \method outperforms both across the board, in success rate, tracking accuracy, and action quality, at about one-tenth of their computational time, while using neither a VOC nor any contact-related reward. This suggests that these mechanisms may be unnecessary and overcomplicate the problem.

\emph{SPIDER}~\cite{pan2026spider} is a sampling-based MPC method without learning. The strong tracking results of its leaderboard entry also support our conclusion that many existing methods overcomplicate physics-based retargeting: with a good reference, even MPC can solve challenging tasks. Notably, unlike the original method, the reference of this entry includes actuation compensation: the position targets are computed so that the robot follows the kinematic motion, the same compensation that our action reference provides to RL. The entry also runs MPC online: for most sequences, the planner replans in closed loop from the simulator state during evaluation while the simulation waits for it. This replanning takes far longer than real time, so the entry is not a real-time controller, whereas replaying its offline plans in open loop performs much worse.

%% file: sections/conclusion.tex
\section{Conclusion}
\label{sec:conclusion}

This abstract asks whether we are overcomplicating physics-based dexterous retargeting. Our results suggest that the problem is not as difficult as the complexity of existing methods implies, even for highly dexterous interactions. Much of its difficulty can be addressed before RL: a kinematic reference and an actuator-aware action reference give RL good starting points in state and action spaces, leaving it to focus on contact interactions and feedback corrections. The resulting framework, \method, needs neither dynamics curricula nor contact supervision, and our experiments show that such mechanisms bring no benefit once both references are in place. This suggests that improving the starting point for learning is a simpler and more effective alternative to adding complexity to the learning process itself. \method thus provides a clean yet strong baseline for future research, and a simple and reliable tool that agentic methods can call to generate robot data from human demonstrations. Beyond dexterous hands, we expect the same principle to benefit other contact-rich tracking problems, such as humanoid loco-manipulation. The full paper will present real-world experiments and more extensive analyses, and we will further explore \method as a tool in agentic data-generation pipelines.

%% file: sections/appendix.tex
\clearpage
\appendices
\section{Kinematic Retargeting Details}
\label{app:kinematic_retarget}

This appendix first analyzes what an interaction mesh tracks, and then details the kinematic retargeting of \method that follows from this analysis.

\subsection{Existing Methods: What an Interaction Mesh Tracks}
\label{app:interaction_mesh}

We derive the three statements that Section~\ref{sec:kinematic_reference} makes about interaction meshes~\cite{yang2025omniretarget,feng2026regrind,wu2026toporetarget}. Each part ends with its conclusion in bold.

\subsubsection{Setup}

Consider one frame in which the robot must reproduce a human grasp on the same object. Let $X^{\mathrm{demo}}$ and $X^{\mathrm{robot}}(\mathbf{q})$ contain the 3D positions of the mesh vertices, i.e., the hand keypoints and the sampled object points, in a common object frame, with one point per row and robot configuration $\mathbf{q}$. Corresponding object points coincide in the two sets, including points on moving parts at their demonstrated joint angles. Both sets use the edges built from the demonstration and the same neighbor weights $w_{ij}$, which are nonnegative, sum to one in each row, and are zero off the edges. With $W=[w_{ij}]$, the Laplacian coordinate of point $i$ is its offset from the weighted mean of its neighbors, $[(I-W)X]_i$, and the mesh loss sums, over all points, the squared difference between the Laplacian coordinates of the two sets. ReGrind uses equal edge weights~\cite{feng2026regrind}. TopoRetarget weights edges by their length $d_{ij}$ in the demonstration, $w_{ij}\propto\exp(-\kappa d_{ij})$ with decay rate $\kappa>0$~\cite{wu2026toporetarget}. \textbf{The two methods differ only in $W$, and the derivation below holds for any such $W$.}

\subsubsection{The Object-Point Coordinates Cancel Out}

Write $E=X^{\mathrm{robot}}(\mathbf{q})-X^{\mathrm{demo}}$, let $e_i$ be its $i$th row, and group the hand keypoints $H$ before the object points $O$. Since $E_O=0$, the difference between the two sets of Laplacian coordinates is
\begin{equation}
    \begin{bmatrix} R_H \\ R_O \end{bmatrix}
    = (I-W)\begin{bmatrix} E_H \\ 0 \end{bmatrix}
    = \begin{bmatrix} (I-W_{HH})E_H \\ -W_{OH}E_H \end{bmatrix},
    \label{eq:mesh_blocks}
\end{equation}
where $W_{OH}$ contains the weights that object points assign to hand neighbors. Up to a common normalization, the mesh loss is $\|R_H\|_F^2+\|R_O\|_F^2=\mathrm{tr}(E_H^\top M E_H)$ with $M=(I-W_{HH})^\top(I-W_{HH})+W_{OH}^\top W_{OH}$. This uses $E_O=0$. If the object differs between the demonstration and the robot scene, for example when retargeting to a larger object, $E_O$ only shifts the targets: hand keypoint $i$ is asked to follow the weighted mean displacement of its object neighbors. \textbf{The object-point coordinates cancel out: the loss is a function of the hand keypoint errors $E_H$ alone, and the object points enter only through the weights in $W$.}

\subsubsection{Every Row Combines Two Constraints}

Let $H_i$ and $O_i$ denote the hand and object neighbors of hand keypoint $i$, and $\alpha_i=\sum_{k\in O_i}w_{ik}$ the total weight on its object neighbors. For $\alpha_i<1$, let $\bar e_i=\sum_{j\in H_i}w_{ij}e_j/(1-\alpha_i)$ be the weighted mean error of its hand neighbors. Row $i$ of~\eqref{eq:mesh_blocks} is then
\begin{align}
    r_i &= e_i-\sum_{j\in H_i} w_{ij}e_j \nonumber\\
        &= \alpha_i e_i+(1-\alpha_i)(e_i-\bar e_i).
    \label{eq:mesh_hand_row}
\end{align}
The first vector is the position error of keypoint $i$ in the object frame, and the second is the error of its offset from its hand neighbors. They are mixed before squaring, so the squared norm also contains the cross term $2\alpha_i(1-\alpha_i)\langle e_i,e_i-\bar e_i\rangle$: the two errors can add or partly cancel. The row of object point $k$ is
\begin{equation}
    r_k=-\sum_{j\in H_k}w_{kj}e_j ,
    \label{eq:mesh_object_row}
\end{equation}
again an object-frame position error, now of a weighted combination of its hand neighbors. It couples these keypoints: if an object point on a handle has the thumb and index fingertips as equally weighted hand neighbors, their equal errors in opposite directions cancel. \textbf{The mesh loss thus contains only the two constraints of Section~\ref{sec:kinematic_reference}, (1)~the positions of hand keypoints in the object frame and (2)~their positions relative to neighboring hand keypoints, weighted and mixed through $\alpha_i$ and $W$.}

\subsubsection{Sampling and Connectivity Change Only the Weights}

By~\eqref{eq:mesh_hand_row} and~\eqref{eq:mesh_object_row}, the object points and the mesh edges act on the loss only through $\alpha_i$, the weights in $\bar e_i$, and the weights $w_{kj}$. The weight $\alpha_i$ balances the two constraints: translating the whole hand by $\Delta$ gives $r_i=\alpha_i\Delta$, whereas moving keypoint $i$ alone gives $r_i=e_i$ for any $\alpha_i$.

\emph{Sampling.} For equal edge weights, $\alpha_i=|O_i|/(|H_i|+|O_i|)$ counts neighbors. With three hand neighbors, going from one to three object neighbors raises $\alpha_i$ from $1/4$ to $1/2$ and multiplies the squared loss of the translation above by four. For distance-based weights,
\begin{equation}
    \alpha_i =
    \frac{\sum_{k\in O_i}\exp(-\kappa d_{ik})}
         {\sum_{j\in H_i\cup O_i}\exp(-\kappa d_{ij})},
    \label{eq:mesh_distance_weight}
\end{equation}
which every added object neighbor still raises.

\emph{Connectivity.} Rebuilding the mesh at each frame adds or removes edges, so $\alpha_i$ and the weights in $\bar e_i$ can jump between two consecutive frames even when the points barely move. Such jumps are undesirable: the demonstrated motion is continuous, so nothing in it calls for an abrupt change in how the two constraints are traded off. To check how often this happens in practice, we rebuild the meshes of ReGrind on the 50 benchmark sequences (100 points per object part, 120\,Hz) and follow the fingertips. We count only the steps in which the distance from the fingertip to the object surface changes by less than 1\,mm, so that the motion itself cannot explain a change of weight. Even in these steps, a fingertip changes its neighbors in one step out of five, and its $\alpha_i$ jumps by at least 0.05 about 3.5 times per second. This happens in all 50 sequences. For a fingertip within 10\,mm of the object, the largest jump takes $\alpha_i$ from $1/2$ to $1$ within one frame: the row of this fingertip switches from an equal mix of the two constraints to tracking its object-frame position alone. How much each jump disturbs the resulting motion also depends on the other terms and constraints of the retargeting step.

\textbf{The point sampling and the mesh connectivity add no constraint: they only set the weights of the two constraints, and rebuilding the mesh at each frame changes these weights abruptly.}

\subsection{Kinematic Retargeting of \method}
\label{app:lean_ik}

Following these conclusions, \method tracks the two constraints directly on a fixed hand skeleton, with weights of our choice. The demonstration is first linearly resampled to 120\,Hz, and the later phases read the resulting reference at the control frequency. It solves all frames under collision constraints, first in sequence and then jointly.

\subsubsection{Objective}
Each hand has 21 keypoints, and $e_i$ is the position error of the corresponding point on the robot hand. The configuration $\mathbf{q}$ contains the finger joint angles and either the joint angles of the arm that carries the hand or, for a floating hand, its wrist pose. The experiments of Section~\ref{sec:experiments} use floating hands. Let $A$ average the neighbors of each hand keypoint on a fixed hand skeleton, in which every finger is a chain that starts at the wrist. We penalize the position error and the local hand shape error separately,
\begin{align}
    E_{\mathrm{geom}}(\mathbf{q})
      ={}& \sum_{i\in H} w_i^{\mathrm{pos}}\|e_i(\mathbf{q})\|^2 \nonumber\\
       &+ \sum_{i\in H} w_i^{\mathrm{hand}}
                \|[(I-A)E_H(\mathbf{q})]_i\|^2 .
    \label{eq:skeleton_tracking}
\end{align}
Squaring the two terms separately removes the cross term of~\eqref{eq:mesh_hand_row}, and the fixed skeleton drops the object rows~\eqref{eq:mesh_object_row} and the changes of connectivity. A fingertip $i$ has just one skeleton neighbor, the last finger joint $p$, so its shape error is
\begin{equation}
    e_i-e_p
    = (x_i^{\mathrm{robot}}-x_p^{\mathrm{robot}})
      -(x_i^{\mathrm{demo}}-x_p^{\mathrm{demo}}),
\end{equation}
the error of the vector from the last joint to the tip.

The relative keypoint weights $w_i^{\mathrm{pos}}+w_i^{\mathrm{hand}}$ are $1$ for each fingertip, $0.1$ for the wrist, and $0$ for the other hand keypoints, which still enter through the shape terms. Giving the wrist room to move helps accommodate differences in finger length, while the fingertip targets remain active even as a finger leaves the surface to reach around a handle. Each keypoint divides its weight equally between the two terms, with two exceptions. The little finger of the Sharpa hand is much longer than that of a human hand, so its position term is weighted lower. The thumb of a dexterous hand can hardly match the kinematic structure of the human thumb, so its shape term, which ties it to its neighboring hand keypoints, is weighted lower. A temporal term penalizes the squared joint velocities, and the whole-trajectory optimization below also penalizes the squared accelerations of the finger joints. \textbf{The objective thus tracks the same two constraints as an interaction mesh, with fixed weights of our choice and without sampling object points or rebuilding a mesh at each frame.}

\subsubsection{Constraints}
The objects follow their demonstrated trajectories. Every frame must satisfy the joint limits of the fingers and the arm, and non-penetration constraints between the robot and the objects and the table, and within the robot itself, including between the two hands.

\subsubsection{Solver}
The solver proceeds in three steps, each running sequential quadratic programming (SQP) on the GPU. \emph{First frame.} Starting from the open hand at the demonstrated wrist pose, to which an arm is first fitted, we solve with a trust region in two stages, first without and then with the hand-object collision constraints. \emph{Sequential pass.} Each later frame takes one SQP step from the solution of the previous frame, which yields a feasible initial trajectory. In this pass, the temporal term can only anchor a frame to the previous one, so the hand lags behind the demonstration. \emph{Whole-trajectory optimization.} SQP over all frames jointly removes this lag. Each iteration linearizes all frames in one batch and solves a single QP that the temporal term couples over time, with a trust region per frame. A step is accepted only if it lowers the total objective and every frame still satisfies the collision constraints. \textbf{Each step thus prepares the next: the first frame gives a collision-free starting pose, the sequential pass extends it into a feasible trajectory, and the whole-trajectory optimization improves tracking and smoothness from this feasible start without violating the constraints.}

\section{Action Retargeting Details}
\label{app:action_retarget}

The kinematic reference specifies the configuration that the robot should reach at each frame. In \bench~\cite{yu2026dexretargetbench}, a hand is either mounted on an arm or floating, with its wrist a free joint driven by a pose servo. Commanding it directly as position targets produces tracking errors, because the position servos have finite gains and the robot's motion is affected by its inertia and joint limits. We therefore compute the action reference $\mathbf{a}^{\mathrm{ref}}$ by offline trajectory optimization. Given the reference states $\{(\mathbf{q}^{\mathrm{ref}}_t,\mathbf{v}^{\mathrm{ref}}_t)\}_{t=1}^{T}$, we optimize one command $\mathbf{u}_t$ per control interval, $t=1,\dots,T-1$, holding joint position targets and, for a floating hand, a wrist pose target, so that the robot, starting from the reference initial state, tracks the whole motion in continuous simulation. We initialize the commands with an inverse-dynamics feedforward and then refine the whole sequence jointly with a box-constrained iterative linear quadratic regulator (iLQR)~\cite{li2004ilqr,tassa2014control}. The optimized commands form the action reference, $\mathbf{a}^{\mathrm{ref}}_t=\mathbf{u}_t$, the base action of the residual policy (Section~\ref{sec:rl}), while the kinematic reference still provides the reset states and the reference states in the observation. By default, this phase disables collisions and drives the object along its demonstrated trajectory. The policy then learns the corrections needed for the interaction under free object dynamics.

\subsection{Objective}

Let $\mathbf{x}_t=(\mathbf{q}_t,\mathbf{v}_t)$ denote the simulation state, $\mathbf{u}_t$ the command held constant over one control interval, and $F_h$ the simulated state transition over the interval length $h$. On a uniform control grid, we solve
\begin{align}
    \min_{\mathbf{u}_{1:T-1}}\quad
    & \sum_{t=1}^{T-1} h\,\ell_{\mathrm{track}}(\mathbf{x}_{t+1},\mathbf{x}^{\mathrm{ref}}_{t+1}) \nonumber\\
    & +\frac{\lambda_a h}{d_u}\sum_{t=3}^{T-1}\big\|S^{-1}\Delta^2\mathbf{u}_t\big\|_2^2
    \label{eq:action_retarget}\\
    \text{s.t.}\quad
    & \mathbf{x}_1=\mathbf{x}^{\mathrm{ref}}_1,\quad
      \mathbf{x}_{t+1}=F_h(\mathbf{x}_t,\mathbf{u}_t), \nonumber\\
    & \mathbf{u}_{\min}\leq\mathbf{u}_t\leq\mathbf{u}_{\max}, \nonumber
\end{align}
where $\Delta^2\mathbf{u}_t=(\mathbf{u}_t-2\mathbf{u}_{t-1}+\mathbf{u}_{t-2})/h^2$.

The tracking term is evaluated at the end of each control interval. It sums the squared errors of all robot degrees of freedom, each divided by the square of a scale that sets its relative weight. These are joint angle errors for the fingers and the arm, and, for a floating wrist, its translation error and its rotation error as a rotation vector. The velocity errors are added with the same relative weights. The smoothness term penalizes the second difference of three consecutive commands. Here $d_u$ is the number of command degrees of freedom, $\lambda_a$ is the smoothness weight, and $S$ is a diagonal matrix of scales, one per command degree of freedom. The joint position targets are bounded by their actuator ranges, and the wrist pose targets are unbounded.

\subsection{Solver}

The solver proceeds in two steps. Inverse dynamics computes the command of each control interval in closed form from the reference states alone, so it cannot correct the deviation of the actual rollout from the reference. iLQR then optimizes the whole command sequence through its simulated rollout, but as a local method it depends on its starting point. \textbf{The first step thus provides a good starting point directly from the reference, and the second removes the remaining tracking error in a few iterations.}

\subsubsection{Inverse-Dynamics Initialization}
For each control interval, we take the mean of the reference positions and velocities at its two ends and estimate the acceleration from the difference of the reference velocities. Inverse dynamics gives the generalized forces required for this motion. Inverting the control laws of the joint position actuators and, for a floating hand, the wrist pose servo converts these forces into commands, which we clip to the actuator ranges. This step turns the forces required by the reference motion into targets that the downstream controller can use directly.

\subsubsection{Whole-Trajectory iLQR Refinement}
We roll out the nonlinear simulation along the current command sequence and linearize the dynamics locally around it. A Riccati backward pass with action bounds then runs block-wise per hand, preserving the coupling between the fingers and the arm or wrist that carries them. A forward line search checks each candidate update in the nonlinear simulation and accepts a command sequence only if it lowers the total cost.

\subsection{Robot Tracking Error Before RL}
\label{app:action_tracking}

\makeatletter
\begin{table}[t]
\centering
\def\tablename{Table}
\long\def\@makecaption#1#2{%
  \setbox\@tempboxa\hbox{\normalfont\footnotesize #1.~~#2}%
  \ifdim\wd\@tempboxa>\hsize
    \parbox[t]{\hsize}{\normalfont\footnotesize\noindent #1.~~#2}%
  \else
    \hbox to\hsize{\normalfont\footnotesize\hfil\box\@tempboxa\hfil}%
  \fi
  \@IEEEtablecaptionsepspace}
\caption{\textbf{Robot tracking error before RL.} Error of the simulated robot with respect to the kinematic reference under different commands, over the 50 sequences.}
\label{tab:action_tracking}
\footnotesize
\setlength{\tabcolsep}{3.2pt}
\begin{tabular}{lcccc}
\toprule
 & \multicolumn{2}{c}{Fingertip (mm)} & \multicolumn{2}{c}{Wrist} \\
\cmidrule(lr){2-3}\cmidrule(lr){4-5}
Command $\mathbf{u}_t$ & mean & max & pos. (mm) & rot. ($^\circ$) \\
\midrule
Kinematic reference $\mathbf{q}^{\mathrm{ref}}_{t}$ & 31.0 & 172.7 & 24.9 & 8.25 \\
Kinematic reference $\mathbf{q}^{\mathrm{ref}}_{t+1}$ & 26.3 & 146.9 & 21.3 & 7.02 \\
Inverse dynamics & 1.4 & 7.9 & 1.0 & 0.33 \\
Inverse dynamics + iLQR & \textbf{0.5} & \textbf{5.1} & \textbf{0.3} & \textbf{0.04} \\
\bottomrule
\end{tabular}
\end{table}
\makeatother

Table~\ref{tab:action_tracking} measures how closely the robot follows the kinematic reference before any RL. For each of the 50 sequences of Section~\ref{sec:setup}, we roll out the robot from the first reference state under a given command sequence, with collisions disabled as in this phase, and compare its state with the kinematic reference at the end of every control interval. The table reports the position error of the fingertips, as its mean over the frames and as its maximum in a sequence, and the mean position and orientation errors of the wrists, all averaged over the sequences.

Commanding the kinematic reference itself, the nominal action when the action reference is removed (Table~\ref{tab:ablation}), leaves the fingertips 31.0\,mm away from the reference on average. Commanding instead the configuration of the next frame, which the robot should reach at the end of the interval, still leaves 26.3\,mm, so this error is the lag of the position servos rather than an offset of one frame. The inverse-dynamics commands reduce it to 1.4\,mm, and iLQR to 0.5\,mm. \textbf{Commanding the desired positions thus leaves the robot centimeters behind the kinematic reference, and action retargeting removes this lag before RL instead of leaving it for RL to learn.}

\section{Interaction Retargeting Details}
\label{app:interaction_retarget}

Phase~3 trains one residual policy per task by RL, starting from both references (Section~\ref{sec:rl}). This appendix details the RL problem and its training, and then the training mechanisms added in the ablations of Table~\ref{tab:ablation}.

\subsection{Action}

The policy acts once per control interval, on the control grid of the action reference. Its output $\mathbf{z}_t\in(-1,1)^{d_u}$ is bounded by a tanh, scaled into the residual $\Delta\mathbf{a}_t=S_\Delta\mathbf{z}_t$, and added to the action reference,
\begin{equation}
    \mathbf{a}_t=\mathrm{clip}\big(\mathbf{a}^{\mathrm{ref}}_t+S_\Delta\mathbf{z}_t,\;\mathbf{u}_{\min},\;\mathbf{u}_{\max}\big),
    \label{eq:residual_action}
\end{equation}
with the actuator ranges of~\eqref{eq:action_retarget}. The diagonal matrix $S_\Delta$ bounds the residual of each command degree of freedom. Before the tanh, the policy is a Gaussian with zero mean at initialization, for every state, and a small standard deviation.
\subsection{Observation}

The observation $\mathbf{s}_t$ contains (1)~the object states at the current and the previous control step, i.e., the position and orientation of every object and the joint angles of articulated objects; (2)~the robot joint positions at these two steps, including the wrist pose of a floating hand; (3)~the robot configuration and the object state of the kinematic reference at the next frame; (4)~the current action reference $\mathbf{a}^{\mathrm{ref}}_t$; (5)~the previous actions; and (6)~the phase $t/T$. The actor and the critic receive the same terms, with noise for the actor only. This is a minimal observation for a tracking policy.

\subsection{Reward}

With the control interval $h$, the reward of one step is
\begin{equation}
    r_t = h\Big[\sum_{k} w_k\exp(-\varepsilon_{k,t}) + c
          - \frac{\lambda_s}{d_u}\big\|S_s^{-1}\Delta^2\mathbf{a}_t\big\|_2^2\Big],
    \label{eq:reward}
\end{equation}
where $k$ runs over five object tracking errors, each normalized by a scale that sets its tolerance. (1)~\emph{Position}: the mean distance between points fixed on the object and their reference positions. (2)~\emph{Orientation}: the mean rotation angle between the parts of the object and their reference orientations. (3)~\emph{Articulation}: the mean absolute error of the hinge angles, which is zero without hinges. (4,\,5)~\emph{Velocity}: the squared errors of the linear and the angular velocity of the object. With several objects, the position, orientation, and velocity kernels are evaluated per object and averaged. Among the weights $w_k$, that of the position is by far the largest. The constant $c>0$ is earned at every step and thus rewards an episode for continuing, and a step that ends in a failure additionally receives a fixed penalty. The last term penalizes the second difference of the commands sent to the robot, in the form of the smoothness term of~\eqref{eq:action_retarget}, with its own $\lambda_s$ and $S_s$.
\subsection{Episodes}

\emph{Resets.} Each episode starts from a frame of the kinematic reference, with the robot and the objects in their reference states and a small uniform noise on the positions. A small share of the episodes (10\%) start at the first frame and run the whole trajectory. The others start at frames drawn by the return-based sampling of SuperMimic~\cite{liao2026supermimic}. The reference is divided into short time bins, and the discounted return obtained from each bin is estimated from the training rollouts. Bins with low returns are drawn more often, while a share of the draws remains uniform over the bins, so that every part of the trajectory keeps being visited. \emph{Truncation.} The episodes of this second kind are cut after a fixed horizon (5\,s), and the value of their last state is bootstrapped. \emph{Termination.} An episode fails when the mean point distance of an object to its reference, the orientation error of a part, or the angle error of a hinge exceeds its threshold in the success criterion of Section~\ref{sec:setup}. It also fails when the contact force between a fingertip and the table exceeds a threshold.
\subsection{Domain Randomization}

The amount of domain randomization is hard to align across methods. To keep the comparison with the baselines simple, our experiments use only a narrow randomization of the physical parameters and a small observation noise, which cover the numerical differences between the training simulation and the independent evaluation of \bench, such as the size of the physics step. Deployment on hardware would need a wider randomization, and we expect training to then take somewhat more iterations.

\subsection{Training}

We train with FlashSAC~\cite{kim2026flashsac} in parallel environments on a single NVIDIA RTX 5090 GPU, with the simulation unmodified from the first step: there is no assistive force on the objects, no change of gravity, and no training stage. Checkpoints are saved at regular intervals, and \bench rolls them out with the deterministic policy, which uses an exponential moving average of the actor weights. All 50 tasks share one configuration, covering the reward, observation, randomization, and hyperparameters of FlashSAC: only the total number of training iterations differs between sequences.

\subsection{Training Mechanisms Added in the Ablations}

The third group of Table~\ref{tab:ablation} adds the following mechanisms to this configuration. \emph{Hand tracking rewards.} Three terms are added to~\eqref{eq:reward}: exponential kernels on the position error and the orientation error of the wrists and on the mean squared error of the finger joint angles, all with respect to the kinematic reference. \emph{Contact reward.} The three contact terms of FlashCHORD~\cite{zhu2026chord} are added with their original weights: a reward for matching the wrench-space support of the demonstrated contacts, and penalties for missed and for unintended contacts. The demonstrated contacts are labeled by a threshold on the distance between the human hand and the object. \emph{VOC curriculum.} During training, a PD wrench with gravity compensation pulls every object part toward its reference pose and velocity, with the gains of FlashCHORD. A curriculum scales this wrench from full assistance down to zero in steps, following the schedule of FlashCHORD, and the rest of the training is unassisted. The critic observes the scale, and the evaluation is never assisted. The first two groups keep the training unchanged. With a replaced kinematic reference, Phases~2 and~3 are rerun on it. Without the action reference, $\mathbf{a}^{\mathrm{ref}}_t$ is replaced by $\mathbf{q}^{\mathrm{ref}}_t$ in~\eqref{eq:residual_action} and in the observation. In every row, all other settings, including the number of training iterations per sequence, are those of \method.

%% file: references.bib
@article{luo2026sonic,
  title   = {{SONIC}: Supersizing Motion Tracking for Natural Humanoid Whole-Body Control},
  author  = {Luo, Zhengyi and others},
  journal = {Science Robotics},
  volume  = {11},
  number  = {117},
  year    = {2026},
  doi     = {10.1126/scirobotics.aed4592}
}

@article{liao2026beyondmimic,
  title   = {{BeyondMimic}: From Motion Tracking to Versatile Humanoid Control via Guided Diffusion},
  author  = {Liao, Qiayuan and others},
  journal = {Science Robotics},
  volume  = {11},
  number  = {117},
  year    = {2026},
  doi     = {10.1126/scirobotics.adx8924}
}

@inproceedings{liao2026supermimic,
  title     = {{SuperMimic}: Scaling Humanoid Whole-Body Control with One Differentiable World Model},
  author    = {Liao, Qiayuan and others},
  booktitle = {Conference on Robot Learning (CoRL)},
  year      = {2026}
}

@inproceedings{dasari2023pgdm,
  title     = {Learning Dexterous Manipulation from Exemplar Object Trajectories and Pre-Grasps},
  author    = {Dasari, Sudeep and Gupta, Abhinav and Kumar, Vikash},
  booktitle = {IEEE International Conference on Robotics and Automation (ICRA)},
  year      = {2023}
}

@inproceedings{chen2024objdex,
  title     = {Object-Centric Dexterous Manipulation from Human Motion Data},
  author    = {Chen, Yuanpei and Wang, Chen and Yang, Yaodong and Liu, C. Karen},
  booktitle = {Conference on Robot Learning (CoRL)},
  year      = {2024}
}

@inproceedings{liu2025dextrack,
  title     = {{DexTrack}: Towards Generalizable Neural Tracking Control for Dexterous Manipulation from Human References},
  author    = {Liu, Xueyi and others},
  booktitle = {International Conference on Learning Representations (ICLR)},
  year      = {2025}
}

@inproceedings{zhao2026dexmachina,
  title     = {{DexMachina}: Functional Retargeting for Bimanual Dexterous Manipulation},
  author    = {Zhao, Mandi and Hou, Yifan and Fox, Dieter and Narang, Yashraj and Mandlekar, Ajay and Song, Shuran},
  booktitle = {International Conference on Machine Learning (ICML)},
  year      = {2026}
}

@inproceedings{li2025maniptrans,
  title     = {{ManipTrans}: Efficient Dexterous Bimanual Manipulation Transfer via Residual Learning},
  author    = {Li, Kailin and Li, Puhao and Liu, Tengyu and Li, Yuyang and Huang, Siyuan},
  booktitle = {IEEE/CVF Conference on Computer Vision and Pattern Recognition (CVPR)},
  pages     = {6991--7003},
  year      = {2025}
}

@inproceedings{pan2026spider,
  title   = {{SPIDER}: Scalable Physics-Informed Dexterous Retargeting},
  author  = {Pan, Chaoyi and others},
  booktitle = {IEEE/RSJ International Conference on Intelligent Robots and Systems (IROS)},
  year    = {2026}
}

@inproceedings{kedia2026simtoolreal,
  title     = {{SimToolReal}: An Object-Centric Policy for Zero-Shot Dexterous Tool Manipulation},
  author    = {Kedia, Kushal and Lum, Tyler Ga Wei and Bohg, Jeannette and Liu, C. Karen},
  booktitle = {Robotics: Science and Systems (RSS)},
  year      = {2026}
}

@inproceedings{zhu2026chord,
  title   = {Learning Dexterous Manipulation Using Contact Wrench Guidance From Human Demonstration},
  author  = {Zhu, Xinghao and others},
  booktitle = {Conference on Robot Learning (CoRL)},
  year    = {2026}
}

@article{lee2026flashdexretarget,
  title   = {{FlashDexRetarget}: Accelerating Dexterous Manipulation Data Generation through Multi-Motion Retargeting},
  author  = {Lee, Kyungmin and others},
  journal = {arXiv preprint arXiv:2610.01849},
  year    = {2026}
}

@inproceedings{feng2026regrind,
  title   = {A Minimalist Retargeting-Guided Reinforcement Learning Recipe for Dexterous Manipulation},
  author  = {Feng, Yunhai and Leung, Natalie and Wang, Jiaxuan and Yang, Lujie and Qi, Haozhi and Culbertson, Preston},
  booktitle = {Conference on Robot Learning (CoRL)},
  year    = {2026}
}

@article{luo2026dexmimic,
  title   = {{DexMimic}: A Generalist Dexterous Hand-Object Tracking Policy via Value-Guided Reset Allocation},
  author  = {Luo, Zhexi and Xu, Zhixuan and Yang, Rui and Xiao, Zeyu and Hou, Yiwen and Shao, Lin},
  journal = {arXiv preprint arXiv:2610.19089},
  year    = {2026}
}

@article{yang2026dextag,
  title   = {{DexTaG}: Tactile-as-Guidance in Reinforcement Learning for Dexterous Manipulation},
  author  = {Yang, Han and Wang, Yian and Song, Yunlong and Xu, Zhenjia and Gan, Chuang},
  journal = {arXiv preprint arXiv:2609.33882},
  year    = {2026}
}

@inproceedings{liang2026contrack,
  title     = {{ConTrack}: Constrained Hand Motion Tracking with Adaptive Trade-off Control},
  author    = {Liang, Yutong and Peng, Quanquan and Qiu, Ri-Zhao and Wang, Xiaolong},
  booktitle = {European Conference on Computer Vision (ECCV)},
  year      = {2026}
}

@inproceedings{lum2025human2sim2robot,
  title     = {Crossing the Human-Robot Embodiment Gap with Sim-to-Real {RL} using One Human Demonstration},
  author    = {Lum, Tyler Ga Wei and Lee, Olivia Y. and Liu, C. Karen and Bohg, Jeannette},
  booktitle = {Conference on Robot Learning (CoRL)},
  year      = {2025}
}

@article{wu2026toporetarget,
  title   = {{TopoRetarget}: Interaction-Preserving Retargeting for Dexterous Manipulation},
  author  = {Wu, Jielin and others},
  journal = {arXiv preprint arXiv:2606.16272},
  year    = {2026}
}

@inproceedings{zhan2024oakink2,
  title     = {{OAKINK2}: A Dataset of Bimanual Hands-Object Manipulation in Complex Task Completion},
  author    = {Zhan, Xinyu and others},
  booktitle = {IEEE/CVF Conference on Computer Vision and Pattern Recognition (CVPR)},
  year      = {2024}
}

@inproceedings{fan2023arctic,
  title     = {{ARCTIC}: A Dataset for Dexterous Bimanual Hand-Object Manipulation},
  author    = {Fan, Zicong and others},
  booktitle = {IEEE/CVF Conference on Computer Vision and Pattern Recognition (CVPR)},
  year      = {2023}
}

@inproceedings{banerjee2025hot3d,
  title     = {{HOT3D}: Hand and Object Tracking in {3D} from Egocentric Multi-View Videos},
  author    = {Banerjee, Prithviraj and others},
  booktitle = {IEEE/CVF Conference on Computer Vision and Pattern Recognition (CVPR)},
  year      = {2025}
}

@inproceedings{liu2024taco,
  title     = {{TACO}: Benchmarking Generalizable Bimanual Tool-ACtion-Object Understanding},
  author    = {Liu, Yun and others},
  booktitle = {IEEE/CVF Conference on Computer Vision and Pattern Recognition (CVPR)},
  year      = {2024}
}

@article{liang2026dextercap,
  title   = {{DexterCap}: Affordable and Automated Capture of Complex Hand-Object Interactions},
  author  = {Liang, Yutong and Xu, Shiyi and Zhang, Yulong and Zhan, Bowen and Zhang, He and Liu, Libin},
  journal = {Computer Graphics Forum},
  volume  = {45},
  number  = {2},
  year    = {2026}
}

@inproceedings{todorov2012mujoco,
  title     = {{MuJoCo}: A Physics Engine for Model-Based Control},
  author    = {Todorov, Emanuel and Erez, Tom and Tassa, Yuval},
  booktitle = {IEEE/RSJ International Conference on Intelligent Robots and Systems (IROS)},
  pages     = {5026--5033},
  year      = {2012}
}

@inproceedings{li2004ilqr,
  title     = {Iterative Linear Quadratic Regulator Design for Nonlinear Biological Movement Systems},
  author    = {Li, Weiwei and Todorov, Emanuel},
  booktitle = {International Conference on Informatics in Control, Automation and Robotics (ICINCO)},
  pages     = {222--229},
  year      = {2004}
}

@inproceedings{tassa2014control,
  title     = {Control-Limited Differential Dynamic Programming},
  author    = {Tassa, Yuval and Mansard, Nicolas and Todorov, Emanuel},
  booktitle = {IEEE International Conference on Robotics and Automation (ICRA)},
  pages     = {1168--1175},
  year      = {2014}
}

@misc{mujocowarp2025,
  title        = {{MuJoCo Warp (MJWarp)}: A {GPU}-Accelerated Version of the {MuJoCo} Physics Simulator},
  author       = {{Google DeepMind} and {NVIDIA}},
  year         = {2025},
  howpublished = {Open-source software}
}

@inproceedings{kim2026flashsac,
  title   = {{FlashSAC}: Fast and Stable Off-Policy Reinforcement Learning for High-Dimensional Robot Control},
  author  = {Kim, Donghu and others},
  booktitle = {Robotics: Science and Systems (RSS)},
  year    = {2026}
}

@article{yang2025omniretarget,
  title   = {{OmniRetarget}: Interaction-Preserving Data Generation for Humanoid Whole-Body Loco-Manipulation and Scene Interaction},
  author  = {Yang, Lujie and others},
  journal = {arXiv preprint arXiv:2509.26633},
  year    = {2025}
}

@misc{yu2026dexretargetbench,
  title        = {{DexRetargetBench}: A Benchmark for Physical Human-to-Robot Retargeting of Dexterous Hand-Object Interaction},
  author       = {Yu, Mingrui and others},
  year         = {2026},
  howpublished = {\url{https://dexretargetbench.github.io/}}
}
